\documentclass{article}

\usepackage{arxiv}

\usepackage[utf8]{inputenc}
\usepackage[T1]{fontenc}
\usepackage{hyperref}
\usepackage{url}
\usepackage{booktabs}
\usepackage{amsfonts}
\usepackage{amsmath,amsthm}
\usepackage{newtxtext,newtxmath}
\usepackage{microtype}
\usepackage{graphicx}
\usepackage[numbers,square,sort&compress]{natbib}
\usepackage[section]{placeins}

\newtheorem{theorem}{Theorem}
\newcommand{\E}{\mathbb E}
\newcommand{\V}{\operatorname{Var}}
\newcommand{\F}{F_\rho}
\newcommand{\vr}{V_{\mathrm{rel}}}
\newcommand{\vi}{V_{\mathrm{int}}}

\title{Rollout Reuse and Allocation in\\Two-Stage LLM Agent Evaluation}
\date{}
\author{Charles Xiao}

\renewcommand{\shorttitle}{Rollout Reuse and Allocation in Two-Stage LLM Agent Evaluation}

\hypersetup{
pdftitle={Rollout Reuse and Allocation in Two-Stage LLM Agent Evaluation},
pdfauthor={Charles Xiao},
pdfkeywords={LLM agent evaluation, checkpoint branching, benchmark design, two-stage sampling, nested Monte Carlo, AgentDojo},
}

\begin{document}
\maketitle
\begin{abstract}
Evaluating an LLM agent on a fixed budget means choosing between reaching a new checkpoint (a saved agent state) and sampling more rollouts from one already reached. Evaluators often decide after a short first stage. We ask two questions about that stage: should its rollouts count toward the estimated failure rate, and should a disagreement (a success and a failure at one checkpoint) trigger wider sampling? Discarding the first stage wastes budget, since even a stage with no failures carries information about a rare rate. Pooling it with later rollouts can bias the estimate, since it sets the size of the second stage. A two-stage estimator that keeps the first-stage mean with a fixed weight avoids both problems. Suppose a checkpoint costs nine rollouts and the whole budget would yield only about two failures. We prove that one such estimator then has a better worst-case variance guarantee than every design in a broad class that discards the first stage, by a small margin. Disagreement is an indirect guide. It shows that rollouts from one checkpoint vary, but not how much checkpoints differ, and whether more rollouts reduce variance depends on how these two kinds of variation compare. In 2,880 AgentDojo rollouts, early disagreements would trigger wider sampling almost everywhere. Under random task draws, even small differences between tasks outweigh the gain from extra rollouts, and the wider batch raises projected variance at the assumed costs.
\end{abstract}

\section{Introduction}
An agent completes a task twice from the same checkpoint. Should the evaluator move on? In our study, nearly a third of the combinations of model, task and checkpoint that passed their first two rollouts failed at least once later. Agent evaluations can repeat entire tasks~\citep{mustahsan}. They can also branch from saved snapshots~\citep{divert} or from states reconstructed by replay~\citep{jia}. In either case the evaluator must split a limited budget between reaching new checkpoints and sampling more rollouts from those already reached. Finding failures and estimating their rate place different demands on that budget.

\begin{figure}[ht]
\centering
\includegraphics[width=.985\linewidth]{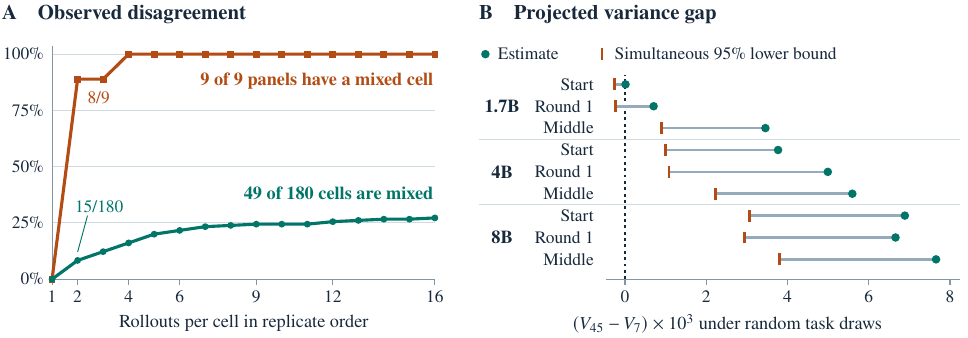}
\caption{\textbf{One disagreement can change a whole batch.} A cell fixes the model, task and checkpoint. Each panel contains 20 cells. Left, the two curves use denominators of 9 panels and 180 cells. Right, the last seven rollouts per cell estimate the variance difference between two hypothetical second batches with 45 or 7 rollouts per visit. Positive values favor 7. The marks give simultaneous one-sided lower bounds under independent sampling, for the post hoc analysis in Section~\ref{sec:projection}.}
\label{fig:panels}
\end{figure}

A common approach spends part of the budget on a short first stage and lets its results guide the rest. Consider a rule that switches to many rollouts per checkpoint as soon as any first-stage checkpoint produces both a success and a failure. In our study such disagreements appear early: after only a few rollouts per checkpoint, the rule would have chosen wider sampling for every model and checkpoint position, and later disagreements never changed that choice (Figure~\ref{fig:panels}).

Why study such a coarse rule? When failures are scarce, a single disagreement can separate two otherwise similar explanations of a low failure rate. Imagine two populations with one failure per thousand rollouts: in one, every checkpoint has that failure probability; in the other, one checkpoint in a thousand always fails and the rest always succeed. Only the first can produce a disagreement within a checkpoint. In either population a first stage can easily end without a single failure. Such a first stage still carries information, but reusing it takes care: when its outcomes determine the size of the second batch, weighting the two means by their observed sample counts can bias the estimate. Discarding the first stage avoids this problem but wastes budget that has already been spent.

This paper separates two questions. The first is whether first-stage rollouts should count toward the final estimate. Suppose a new checkpoint costs as much as nine rollouts and failures are so rare that even spending the whole budget on rollouts would be expected to produce only about two of them. We prove that a two-stage estimator that keeps the first-stage mean with a fixed weight then has a better worst-case variance guarantee than any design in a broad class that discards the first stage (Theorems~\ref{thm:lower} and~\ref{thm:upper}). The advantage is real but small, and Section~\ref{sec:retain} states the exact conditions. The second question is whether a disagreement should trigger wider sampling. A disagreement shows that rollouts from the same checkpoint vary, but not how much checkpoints differ from one another, and that comparison decides whether more rollouts per checkpoint pay off. We examine this question in AgentDojo~\citep{agentdojo}, where failures are common, keeping the first stage in every design so that only the width changes. If tasks are drawn at random, the wider batch is projected to increase variance. In the balanced designs we compare, where every task is covered, it reduces variance whenever outcomes vary within tasks. Whether a disagreement justifies wider sampling therefore depends on how tasks enter the evaluation.

\section{Related Work}
\label{sec:related}
\paragraph{Choosing a width.}
Nested Monte Carlo already gives the variance decomposition we use in Section~\ref{sec:model} and the best continuous number of inner samples per outer draw~\citep{dickmann}. Maximin allocation over a range of intraclass correlations also arises in cluster trials~\citep{breukelen}.\nocite{xiao2026abstention} For a fixed number of agent trials, Mustahsan et~al.~\citep{mustahsan} compare adding tasks with repeating each task. Qiu~\citep{qiu} uses earlier evaluations to plan how many sources and problems to sample. We ask what an evaluator can guarantee when it must learn how to allocate a budget from the same rollouts it pays for.

\paragraph{Using first-stage rollouts twice.}
Statistics calls a first stage that guides allocation a \emph{pilot}. Cai and Rafi~\citep{cai} show how noisy first-stage estimates can hurt allocation. Yamin~\citep{yamin} compares reusing and excluding first-stage data in two-wave treatment experiments. On a fixed set of tasks, Shen et~al.~\citep{shen} use first-stage outcomes to allocate further rollouts and combine the two stages with prespecified weights. Our comparison charges for each new random checkpoint and allows the discarded first stage to stop adaptively. The finite-budget gap depends on the class of estimators available after that first stage.

\paragraph{Branching from agent states.}
DIVERT explores alternative user responses at selected points in a conversation~\citep{divert}. Jia et~al.~\citep{jia} measure mixed outcomes after exposure to a prompt injection in AgentDojo and correct between-state variance for finite replication. Our empirical study instead tests whether disagreement at one checkpoint warrants more rollouts at every new checkpoint in a batch of benign utility evaluations.

\section{Sampling Model}
\label{sec:model}
Drawing a checkpoint $X$ costs $a$ units. We call each independent draw a \emph{root}. Its \emph{width} $m$ is the number of rollouts sampled from that checkpoint, each costing one unit. Conditional on $X$, the binary failure indicators $Y_1,\ldots,Y_m$ are independent with mean $\theta(X)$. New roots include fresh randomness for their rollouts. We estimate the failure probability of one rollout from the specified population. Write
\begin{equation}
 p=\E\theta,\qquad B=\V(\theta),\qquad W=\E[\theta(1-\theta)],\qquad
 v=p(1-p)=B+W>0,\qquad \rho=B/v.
 \label{eq:components}
\end{equation}
The intraclass correlation $\rho$ is the correlation between two rollouts from the same root. For $n$ roots of equal width $m$, the mean of their averages has variance $(B+W/m)/n$. Increasing width averages away only $W$. If the budget buys fewer roots as a result, the contribution $B/n$ grows. Ignoring integer constraints, the width that minimizes variance per unit cost is $\sqrt{a(1-\rho)/\rho}$~\citep{dickmann}.

\begin{figure}[ht]
\centering
\includegraphics[width=.985\linewidth]{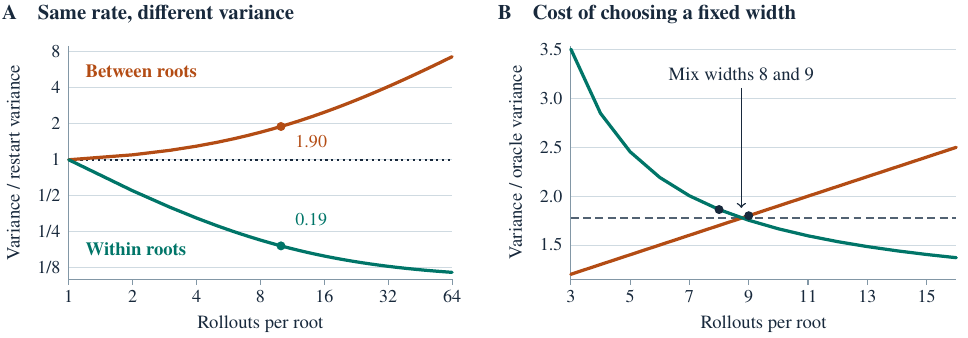}
\caption{\textbf{The same failure rate can favor opposite allocations.} With $a=9$ and fractional root counts, width 10 has 90\% higher variance than restarting when all variation is between roots. Its variance is 81\% lower when all variation is within roots. On the right each curve uses its own oracle denominator. Randomizing between 8 and 9 equalizes the two ratios at $16/9$ (dashed line).}
\label{fig:geometry}
\end{figure}

The evaluator observes which labels belong to the same root. It cannot condition the allocation on task identity, message content, a score or a variable cost that reveals $\theta$. A benchmark with known task identities permits other designs, as we show in Section~\ref{sec:balance}. For $m\in\{1,\ldots,64\}$ define
\begin{equation}
\F(m)=(a+m)\bigl[\rho+(1-\rho)/m\bigr],\quad
\vr=\frac{v}{T}\min_m\F(m),\quad
\vi=v\min_m\frac{\rho+(1-\rho)/m}{\lfloor T/(a+m)\rfloor}.
\label{eq:oracles}
\end{equation}
Both oracles know $\rho$ and choose a single integer width. The relaxed oracle may buy a fractional number of roots, while the integer oracle spends at most $T$ on complete roots, so $\vr\le\vi$. We compare each estimator's variance to the oracle for the same law of $\theta$, then take the supremum of this ratio over all laws with mean $p$. Figure~\ref{fig:geometry} illustrates the two extreme laws.

\section{When Retaining the First Stage Improves the Worst Case}
\label{sec:retain}
Fix $a=9$ and the cap of 64. We compare two ways of using first-stage labels, both unbiased for every $p$. Neither estimator is given $p$; the range of $Tp$ below only specifies where we evaluate their risks.

\subsection{A Lower Bound for Discarding the First Stage}
A randomized first stage can open roots, revisit them up to the cap and stop using all grouped labels so far. Conditional on that first stage and the random seed used for allocation, the final design specifies fresh independent roots, widths $m_i$ and weights $w_i$ with $\sum_iw_i=1$. It estimates $p$ by $\sum_iw_i\bar Y_i$ using only the new root averages. Every history must fit the total budget. The class includes skipping the first stage entirely. It excludes using its labels as control variates, continuing its roots for the final estimate or adapting weights to the final outcomes.

\begin{theorem}\label{thm:lower}
For $T\ge2160$ and $0<Tp\le 2.4$, every design in this class has worst-case variance ratio at least $16/9$ relative to $\vr$ and at least $2263/1296$ relative to $\vi$. If $T$ is a positive integer multiple of 2160, the latter bound improves to $511/288$.
\end{theorem}

The proof compares a homogeneous population H ($\theta=p$) with a deterministic population C ($\theta\in\{0,1\}$). For a fixed random seed, the same all-success first-stage history leads to the same final design in both populations. Extending that history reduces the probability of seeing it but also reduces the remaining budget. In this range the latter cost dominates in a weighted lower bound. Appendix~\ref{app:lower} makes this tradeoff explicit.

\subsection{An Upper Bound for Keeping It with a Fixed Weight}
Draw $n=\lfloor T/36\rfloor$ roots at width 9. A root is \emph{mixed} if it produces both outcomes. Write $I=1$ if any first-stage root is mixed and $I=0$ otherwise. Let $\bar Y_1$ be the first-stage mean and $\bar Y_2$ the mean of a fresh batch. Use
\begin{equation}
 m=7+38I,\qquad n_m=\left\lfloor\frac{T}{2(9+m)}\right\rfloor,\qquad
 \widehat p=\tfrac12\bar Y_1+\tfrac12\bar Y_2.
 \label{eq:rule}
\end{equation}
The second batch draws $n_m$ roots of width $m$. Each stage costs at most half of $T$. We chose widths 9, 7 and 45 from the analytic bounds alone, without optimizing over widths. Other choices may improve the guarantee.

\begin{theorem}\label{thm:upper}
For $T\ge2160$ and $1.8\le Tp\le2.4$, the estimator in \eqref{eq:rule} is unbiased and its variance ratio to either oracle is below 1.744 for every law of $\theta$ with mean $p$. For positive integer multiples of 2160 the ratio is below 1.715.
\end{theorem}

The second mean has expectation $p$ given the first stage, so the two means are uncorrelated even though $m$ depends on first-stage outcomes. Weighting by realized sample counts could give the first stage a weight correlated with its own outcomes. The proof in Appendix~\ref{app:upper} instead bounds the probability of switching and keeps the weights fixed.

\paragraph{Size and scope of the gap.}
The general integer bounds are close, $1.74614\ldots$ against at most $1.74331$. At $T=2160$, the sharper bounds apply: $511/288\approx1.774$ against below $1.715$, a reduction of at least 3.3\% in the worst-case ratio. The band at this budget is $0.0833\ldots\%$ to $0.1111\ldots\%$. If the band were known to the estimator and bias allowed, even the constant $2.1/T$ would have squared error at most $0.09/T^2$. The theorems concern unbiased estimation with the specified information and comparator. They leave unrestricted minimax mean squared error open.

\subsection{What a Disagreement Measures}
\label{sec:signal}
\begin{figure}[ht]
\centering
\includegraphics[width=.657\linewidth]{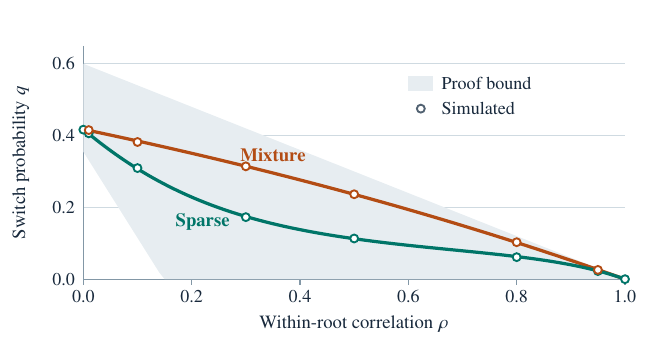}
\caption{\textbf{Disagreement frequency is not determined by the correlation.} Probability that rule~\eqref{eq:rule} switches to width 45 at $T=2160$ and $p=0.001$. The sparse and mixture populations of Section~\ref{sec:sim} have the same variance at every fixed width. Curves are exact, and dots give the switching frequency in 50,000 simulated evaluations. The shaded band is the bound~\eqref{eq:switch} from the proof of Theorem~\ref{thm:upper}, which holds for every law when $T\ge2160$ and $1.8\le Tp\le2.4$.}
\label{fig:switch}
\end{figure}

Let $d_k=1-\E[\theta^k+(1-\theta)^k]$ be the probability that $k$ rollouts from a random root disagree. For $n$ independent roots the chance of at least one mixed root is $q=1-(1-d_k)^n$. At $k=2$, $d_2=2W$, so pairwise disagreement measures only the within-root component, whereas choosing a width requires $W$ relative to $B$. The indicator $I$ retains less still. As $n$ grows, $q$ tends to one for every fixed $d_k>0$, even when almost all variation lies between roots. In the theorem, $q\le 9np\le0.6$ because a mixed root requires a failure. Figure~\ref{fig:switch} shows $q$ for two populations from Section~\ref{sec:sim} that have the same variance at every fixed width. At $\rho=0.5$ the rule switches with probability 0.11 in one and 0.24 in the other.

Write $V_m=(B+W/m)/n_m$ for the variance of the second batch, and let $\widehat p_7$ keep the same first stage and always use width 7 next. Conditional expectation gives the exact difference
\begin{equation}
 \V(\widehat p)-\V(\widehat p_7)=\tfrac14 q\,(V_{45}-V_7).
 \label{eq:effect}
\end{equation}
The frequency of disagreement scales the effect of the switch. For $q>0$, its sign depends entirely on the second-stage design. We can therefore investigate this sign separately from the value of retaining the first mean.

\section{Where the Two-Stage Rule Helps and Where It Loses}
\label{sec:sim}
Two controls separate the components of the rule. One retains the first stage and always uses width 7 next, while the other keeps the switch but discards the first stage. A static minimax design spends the full budget on one randomly chosen width, offering a stronger alternative to reuse than paying for and discarding half a budget.

For a sparse population, put $b=p+\rho(1-p)$ and draw $\theta=b$ with probability $p/b$, zero otherwise. For a second population, mix a constant $\theta=p$ with probability $1-\rho$ and an independent Bernoulli draw of mean $p$ with probability $\rho$. These laws match in their first two moments, so every fixed width has identical variance in both. The probability of a mixed root depends on higher moments and can differ.

We crossed $\rho\in\{0,0.01,0.1,0.3,0.5,0.8,0.95,1\}$ with the two families, counting coincident endpoints once. For each of the resulting 14 populations in each of six settings we simulated 50,000 independent evaluations. We drew multinomial histograms of the root failure counts, sharing draws for common designs in the same replicate. All calculations included zero estimates. We fixed the rule before running the simulations. Appendix~\ref{app:mc} describes the baselines and numerical checks.

\begin{table}[ht]
\centering
\caption{\textbf{Variance ratios on the simulation grid.} Variance relative to the best fixed integer width at $a=9$. H and C are the homogeneous and deterministic populations. Maxima are over 14 populations per column group. The plug-in rows use simulated mean squared error divided by oracle variance. All other entries are analytic. Lower is better.}
\label{tab:checks}
\begin{tabular}{@{}lrrrrrr@{}}
\toprule
&\multicolumn{3}{c}{$T=2160,\ p=10^{-3}$}&\multicolumn{3}{c}{$T=21600,\ p=10^{-4}$}\\
\cmidrule(lr){2-4}\cmidrule(l){5-7}
Method & H & C & Max & H & C & Max\\
\midrule
Restart every time & 8.750 & 1.000 & 8.750 & 8.750 & 1.000 & 8.750\\
Always 64 & 1.018 & 7.448 & 7.448 & 1.001 & 7.322 & 7.322\\
Always 9 & 1.750 & 1.800 & 1.800 & 1.750 & 1.800 & 1.800\\
Static minimax & 1.776 & 1.776 & 1.776 & 1.776 & 1.776 & 1.776\\
Fixed stages, 9 then 7 & 1.882 & 1.706 & 1.882 & 1.875 & 1.700 & 1.875\\
Switch, discard first stage & 3.224 & 3.224 & 3.389 & 3.207 & 3.200 & 3.377\\
Plug-in, default 1 & 3.592 & 1.360 & 3.592 & 3.621 & 1.443 & 3.621\\
Plug-in, default 9 & 1.575 & 1.746 & 1.810 & 1.589 & 1.798 & 1.808\\
\textbf{Switch, retain first stage} & 1.681 & 1.706 & \textbf{1.706} & 1.677 & 1.700 & \textbf{1.700}\\
\bottomrule
\end{tabular}
\end{table}

\begin{figure}[ht]
\centering
\includegraphics[width=.985\linewidth]{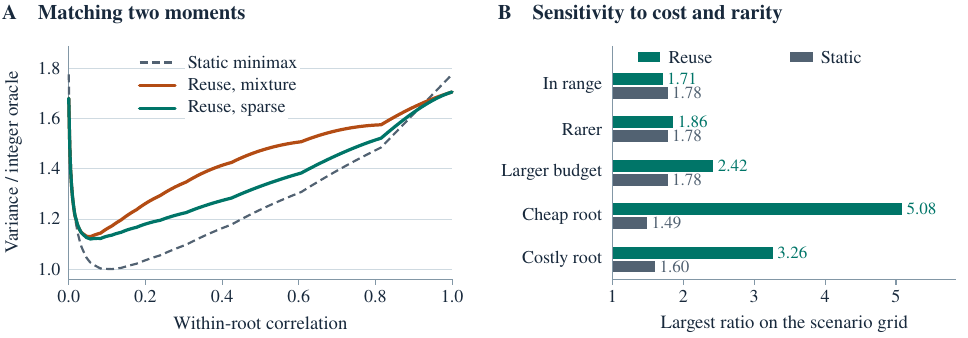}
\caption{\textbf{Sensitivity of the variance ratio.} Panel A fixes $T=2160$, $p=0.001$, $a=9$. Panel B changes one parameter at a time, in order, from the same baseline. The four changes are $p=0.0001$, $T=21600$, $a=1$, and $a=36$. Each bar reports the largest analytic variance ratio on 14 populations. The static rule is recomputed for the new costs. The reuse rule keeps its original widths.}
\label{fig:risk}
\end{figure}

\paragraph{Which part of the rule helps?}
At $T=2160$ the maximum ratio drops from 3.389 to 1.706 when we keep the first stage and use the same switch (Table~\ref{tab:checks}). Holding reuse fixed, adding the switch lowers the maximum from 1.882 to 1.706. The static baseline reaches 1.776. Much of the apparent gain over discarding half the budget disappears against this stronger baseline. At intermediate correlations the static rule sometimes has a lower variance ratio than the reuse rule (Figure~\ref{fig:risk}).

\paragraph{When the rule loses.}
With equal costs for a root and a rollout, the largest grid ratio is 5.08 for the retained switch and 1.49 for static allocation. Increasing $T$ tenfold at fixed $p=0.001$ gives $Tp=21.6$. Disagreement then often triggers width 45, and the maximum reaches 2.42. Decreasing $p$ tenfold at the original budget also removes the grid advantage. At $T=2160$ and $p=0.001$, the reuse estimator returned zero in 36.4\% of simulated evaluations under H and 88.2\% under C. A one-sided 95\% upper bound from 127 independent all-zero roots under C is $1-0.05^{1/127}\approx0.0233$. Counting all rollouts as independent would overstate the evidence. A smaller variance ratio alone provides little support for certifying a rate as low as $p=0.001$.

\newcommand{\panelRows}{%
1.7B & Start & 307 & 1 & 4 & 5 & $0.039$ & $1.144$ & $0.013$ & $-0.255$ \\
 & Round 1 & 285 & 1 & 5 & 6 & $0.321$ & $2.694$ & $0.705$ & $-0.242$ \\
 & Middle & 249 & 2 & 5 & 6 & $0.610$ & $3.113$ & $3.456$ & $0.897$ \\
\addlinespace[3pt]
4B & Start & 256 & 2 & 5 & 5 & $0.717$ & $3.199$ & $3.768$ & $1.003$ \\
 & Round 1 & 258 & 2 & 6 & 6 & $0.870$ & $3.291$ & $4.992$ & $1.082$ \\
 & Middle & 213 & 2 & 6 & 7 & $0.746$ & $3.219$ & $5.596$ & $2.220$ \\
\addlinespace[3pt]
8B & Start & 179 & 3 & 6 & 6 & $0.798$ & $3.251$ & $6.889$ & $3.063$ \\
 & Round 1 & 197 & 2 & 3 & 4 & $0.801$ & $3.253$ & $6.659$ & $2.933$ \\
 & Middle & 145 & 0 & 4 & 4 & $0.885$ & $3.298$ & $7.657$ & $3.797$ \\%
}

\section{When Disagreement Justifies Wider Sampling}
\label{sec:live}
We sampled 2,880 rollouts from 60 AgentDojo checkpoints with three Qwen3 models. They show how much disagreement a short first stage misses. Whether the disagreements it detects justify more rollouts per checkpoint depends on how the evaluator samples tasks and what each visit costs.

\subsection{Tasks, Checkpoints and Models}
We selected 20 tasks with successful multistep traces in the pinned AgentDojo simulator~\citep{agentdojo}. No task contained an attack. We saved each checkpoint at the start, after one round of tool calls and replies, and after round $\max(2,\lfloor r/2\rfloor)$ of an archived trace with $r$ tool rounds. We call these positions Start, Round 1 and Middle. Other models supplied the histories. At each of the 60 checkpoints we ran Qwen3-1.7B, 4B and 8B~\citep{qwen}. We used four-bit weights and disabled thinking. Each rollout could use up to eight new assistant turns and 512 generated tokens.

A \emph{cell} fixes one model, one task and one checkpoint position, while a \emph{panel} fixes the model and position across the same 20 tasks. We inspected two rollouts from each of 180 cells, then added 14 rollouts to every cell and used all 2,880 native utility labels, including truncated rollouts. Independent replay of recorded actions reproduced every final simulator state and grade. Appendix~\ref{app:protocol} gives the selection rules, inference settings and replay checks, and Appendix~\ref{sec:archive} tests branch replay on the 613 archived traces from which we selected these 20 tasks.

There were 2,089 failures (72.5\%), and even the lowest panel had 145 failures in 320 rollouts. These rates lie far outside the rare-event regime of Theorem~\ref{thm:upper}. In this common-failure setting, we project how the second-stage allocation affects variance while holding the use of first-stage rollouts fixed. The experiment includes no arm that discards first-stage rollouts.

\subsection{A Few Early Disagreements Trigger Wider Sampling}
Of the 180 cells, 31 passed every rollout and 100 failed every rollout. The remaining 49 produced both outcomes. The first two rollouts identified 15 of those 49 cells. Of 44 cells with two initial passes, 13 later failed at least once, accounting for 50 failures among 616 additional rollouts. Conversely, 21 of 121 cells with two initial failures later passed. These counts describe discovery within 16 rollouts, and more rollouts could change the classification again.

For a fixed panel with independent rollouts within and across the 20 cells, the probability of at least one mixed cell after $k$ rollouts per task is
\begin{equation}
 q_{\rm panel}(k)=1-\prod_{i=1}^{20}\bigl[\theta_i^k+(1-\theta_i)^k\bigr].
 \label{eq:panel}
\end{equation}
Eight panels already met the condition at $k=2$, and all nine met it at $k=4$. By the rule's decision point $k=9$, the number of mixed cells had increased to 44 without changing any of those nine decisions (Figure~\ref{fig:panels}). Across all cells the mean fraction of the 120 unordered pairs that disagreed was 9.14\%. Pairs share rollouts and cannot be counted as independent replicates.

\begin{table}[ht]
\centering
\caption{\textbf{Observed outcomes and projected second-stage variances.} For each row of 20 cells, $F$ counts failures in 320 rollouts and $M_k$ counts cells with both outcomes in the first $k$ rollouts. All four projections assume uniform task draws with replacement and use rollouts 10 to 16. The lower bound $L$ also uses a contrast chosen from rollouts 1 to 9. The difference and its lower bound are scaled by $10^3$. Positive differences favor width 7.}
\label{tab:live}
\setlength{\tabcolsep}{5pt}
\begin{tabular*}{\linewidth}{@{\extracolsep{\fill}}llrrrrrrrr@{}}
\toprule
& & \multicolumn{4}{c}{Observed} & \multicolumn{4}{c}{Projected under random task draws}\\
\cmidrule(lr){3-6}\cmidrule(l){7-10}
Qwen3 & Position & $F$ & $M_2$ & $M_9$ & $M_{16}$ & $\widehat\rho$ & $\widehat V_{45}/\widehat V_7$ & $10^3\widehat\Delta$ & $10^3L$\\
\midrule
\panelRows
\bottomrule
\end{tabular*}
\end{table}

\subsection{Would a Wider Second Batch Reduce Variance?}
\label{sec:projection}
Consider the uniform mean of the 20 latent failure probabilities in a panel. Suppose each new visit draws a task independently with replacement, pays nine units to reach its checkpoint and pays one per rollout. The second-stage budget of 1,080 units buys 20 visits at width 45 or 67 at width 7. We apply this budget only to the projected second batch. The observed first stage, nine rollouts on each of 20 fixed tasks, would cost 360 units under this convention. Theorem~\ref{thm:upper} instead requires at least 60 independent first-stage roots, and no cell received 45 rollouts.

\begin{figure}[ht]
\centering
\includegraphics[width=.657\linewidth]{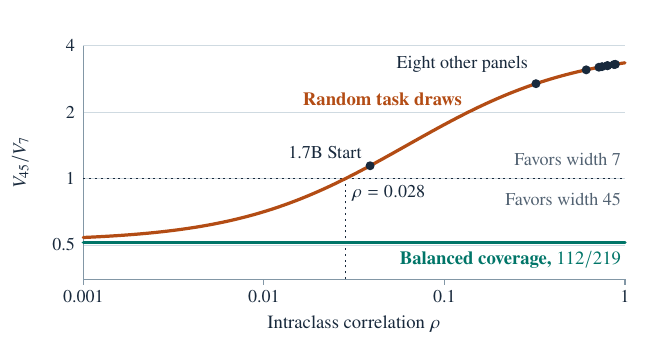}
\caption{\textbf{The sampling design sets the width threshold.} Projected second-stage variance ratio $V_{45}/V_7$ for the budget of Section~\ref{sec:projection}. Under random task draws the ratio depends only on $\rho$ and exceeds one, favoring width 7, when $\rho>431/15236\approx0.028$. Under the balanced designs of Section~\ref{sec:balance} it equals $112/219$ whenever $W>0$. Dots mark the nine panel estimates from Table~\ref{tab:live}, which lie on the curve because $\widehat V_{45}/\widehat V_7$ is the same function of $\widehat\rho$.}
\label{fig:threshold}
\end{figure}

\paragraph{The decision threshold.}
With $B$ and $W$ defined by the uniform distribution over the panel, the variance difference is
\begin{equation}
 \Delta=V_{45}-V_7
 =\frac{B+W/45}{20}-\frac{B+W/7}{67}
 =\frac{14805B-431W}{422100}
 =\frac{15236B-431v}{422100}.
 \label{eq:delta}
\end{equation}
Width 7 has lower projected variance whenever $\rho>431/15236\approx0.0283$, and Figure~\ref{fig:threshold} plots the ratio $V_{45}/V_7$ against $\rho$. The threshold is low because 45 rollouts per visit leave only 20 opportunities to draw a new task. Even a small between-task component can offset the benefit of more rollouts.

\paragraph{An estimate from disjoint rollouts.}
We used rollouts 1 to 9 for the decision and rollouts 10 to 16 for a post hoc projection. For task $i$, let $u_i$ and $s_i^2$ be the mean and sample variance of the $H=7$ failure indicators for rollouts 10 to 16. Each indicator is 1 for a failure and 0 for a success. We use $N=20$ and $\bar u=N^{-1}\sum_i u_i$. We computed
\begin{equation}
 \widehat W=\frac1N\sum_i s_i^2,\qquad
 \widehat B=\frac1N\sum_i(u_i-\bar u)^2-\frac{N-1}{NH}\widehat W,\qquad
 \widehat V_m=\frac{\widehat B+\widehat W/m}{n_m}.
 \label{eq:moments}
\end{equation}
Under independent sampling with stable cell probabilities, the expected uncorrected dispersion is $B+(N-1)W/(NH)$. Subtracting the noise term gives an unbiased estimate of $B$ and hence of $\Delta$. We retain negative estimates in sensitivity calculations. The ratios in Table~\ref{tab:live} are descriptive. Neither the variance ratio nor $\widehat\rho=\widehat B/(\widehat B+\widehat W)$ inherits unbiasedness.

All nine point estimates of $\Delta$ are positive. In eight panels the projected variance at 45 is 2.69 to 3.30 times that at 7. In the remaining panel, 1.7B at Start, the estimated difference is only $0.0000131$. Nearly every rollout in that panel failed, leaving little information about how much tasks differ.

\paragraph{A conservative check on the sign.}
We use the early rollouts to specify a direction along which task failure rates might differ. Let $x_i$ be the failure fraction in the first nine rollouts, $z_i=(x_i-\bar x)/\sqrt{N^{-1}\sum_j(x_j-\bar x)^2}$, and set all $z_i=0$ if the denominator vanishes. The last seven rollouts measure the contrast $S=N^{-1}\sum_i z_i u_i$. Conditional on the early rollouts, centering and Cauchy--Schwarz give $\E[S\mid x]=N^{-1}\sum_i z_i(\theta_i-p)\le\sqrt B$.

Assume the last $NH$ rollouts within a panel are mutually independent conditional on its early rollouts and have the same cell probabilities. The sum of squared ranges in this weighted average is at most $1/(NH)$. Hoeffding's inequality~\citep{hoeffding} and a union bound over $J=9$ panels imply that, for this fixed analysis, all nine $\Delta$ values simultaneously satisfy $\Delta\ge L$ with probability at least $0.95$, where
\begin{equation}
 B_{\rm lo}=\left[S-\sqrt{\frac{\log(J/0.05)}{2NH}}\right]_+^2,
 \qquad L=\frac{15236B_{\rm lo}-431/4}{422100}.
 \label{eq:lower}
\end{equation}
Here $[t]_+=\max(t,0)$ and $v\le1/4$. The union bound requires no independence across panels. With radius 0.1362, seven of the nine lower bounds are positive. For 1.7B at Start and Round 1 the sign remains unresolved by this check. We chose the analysis after seeing the data. Its nominal coverage applies to the stated fixed procedure under the sampling model and does not account for that choice.

\subsection{Sensitivity to the Split and to Individual Tasks}
\label{sec:splits}
We enumerated the $\binom{16}{7}^{20}$ equally weighted ways to split the rollouts within each panel into nine for the decision and seven for the projection. In eight panels more than 99.99\% of splits both triggered width 45 and gave $\widehat\Delta>0$. The share was 83.66\% for 1.7B at Start. These conditional frequencies measure sensitivity to replicate order. They carry no confidence interpretation. Appendices~\ref{app:protocol} and~\ref{app:splits} give the count and the mean effect across splits.

Deleting one task at a time and reweighting the others uniformly left $\widehat\Delta>0$ for every deletion in the eight stronger panels. At 1.7B Start, removing Slack task 1 lowered the ratio from 1.144 to 0.188. The nine-rollout first stage still contained a mixed cell. The decision stayed the same even when the projected preference reversed.

\subsection{Balanced Task Coverage Reverses the Comparison}
\label{sec:balance}
Suppose the evaluator knows the task list and can ensure that every task is visited. Keep the same uniform estimand, costs per visit and budget. Average all rollouts for each task first, then weight the 20 task means equally. Width 45 covers every task once. Width 7 allows three visits to each task plus one extra visit to each of seven tasks selected uniformly without replacement, independently of outcomes. The conditional mean of the estimator is the same for every assignment of the extra visits. Averaging its variance over assignments gives
\begin{equation}
 V^{\rm bal}_{45}=\frac{W}{900},\qquad
 V^{\rm bal}_{7}=\frac{W}{20}\left(\frac{13}{20}\frac1{21}+\frac{7}{20}\frac1{28}\right)
 =\frac{73W}{33600}.
 \label{eq:balance}
\end{equation}
For $W>0$ the ratio is $112/219\approx0.511$, the flat line in Figure~\ref{fig:threshold}. Both variances vanish if $W=0$. Under these two balanced designs the wider option buys more rollouts without reducing task coverage. The between-task component has disappeared because no task can be missed or overweighted. This calculation compares two feasible allocations. A system that caches checkpoints across visits or varies width by task has other options.

\section{Implications and Limitations}
\label{sec:discussion}
\paragraph{Decide what varies across evaluations.}
For random checkpoint draws, measure pairwise disagreement and the marginal failure rate. Under the model they identify $W$ and $v$, although both can be hard to estimate from rare labels. For a fixed roster with mandatory coverage, keep task weights explicit. A high between-task variance alone then gives little reason to stop repeating tasks.

\paragraph{Measure the relevant cost.}
Restoring and prefilling an archived prefix averaged 0.298 seconds over 360 instances, compared with 2.387 seconds for a rollout. Because restoration omits generating the original history, the nine-to-one cost assumption remains hypothetical. Variable rollout lengths, shared caches and informative stopping costs also fall outside the theorem.

\paragraph{Limits of the empirical evidence.}
All 20 tasks have known successful solutions, and the nine panels share them. None contains an attack, so the panels do not measure failures induced by injected content, such as refusals of legitimate work after a false warning in a retrieved document~\citep{xiao2026abstention}. Checkpoint position changes both the work remaining and the information available, so differences across positions have no causal interpretation. Other models wrote the histories that lead to the Round 1 and Middle checkpoints, so failure rates at those positions describe how Qwen3 completes those prefixes, not how it performs when run from the start. Quantization, chat templates and rollout limits all affect utility. Distinct seeds and successful replay do not establish that rollouts were independent.

A direct test of reuse would prespecify an event and root distribution, measure costs and repeat complete evaluations at equal budgets. Pairing both estimators on the same first stage and second batch would isolate the effect of keeping labels. A full-budget static baseline and an independent reference rate would put that effect in context.

\section{Conclusion}
When failures are rare, an evaluator often spends part of its budget on a first stage of rollouts and then decides how to spend the rest. This paper separates two questions about that practice: whether the first-stage rollouts should count toward the final estimate, and whether a disagreement among them should trigger wider sampling.

The answer to the first question is to keep them, with a fixed weight. Even a first stage that sees no failures carries information about the failure rate, and setting it aside wastes budget that has already been spent. Under the conditions of our theorems on cost, budget and failure rate, an estimator that keeps the first-stage mean with a fixed weight has a better worst-case guarantee than any design in a broad class that discards the first stage. Weighting the two stages by their sample sizes instead can bias the estimate, because the first stage decides how large the second one is. The guaranteed margin is small, and a simple design that skips the first stage comes close in our simulations. When a new checkpoint costs no more than a rollout, that simple design does better than our two-stage rule. Keeping the first stage is a guarantee under stated conditions, not a large or universal saving.

The answer to the second question depends on how tasks enter the evaluation. A disagreement shows that rollouts from the same checkpoint vary, but it does not show how much checkpoints differ from one another, and that comparison decides whether wider sampling pays off. In our AgentDojo study, a few early disagreements would have triggered wider sampling for almost every model and resume point, whether the agent resumed at the start of a task, after its first tool round or midway through. If tasks are drawn at random, the wider batch is projected to increase variance. In the balanced designs we compared, where every task is covered, the wider batch reduces variance whenever outcomes vary within tasks.

The practical lesson is to decide how tasks enter the evaluation, and what each new checkpoint costs, before treating a disagreement as a reason to sample more widely.

\FloatBarrier
\bibliographystyle{unsrtnat}
\bibliography{references}
\clearpage
\appendix
\section{Proof of Theorem~\ref{thm:lower}}
\label{app:lower}
\begin{proof}
Use two laws. Under H, every root has probability $p$. Under C, $\theta$ equals one with probability $p$ and zero otherwise. These laws have $\rho=0$ and $\rho=1$, respectively. Their relaxed variance factors $\min_m\F(m)$ are $73/64$ and 10.

\paragraph{The cost of committing to a design.}
For any fixed fresh design with budget $D$, let $R_H,R_C$ denote its variance ratios to the full-budget relaxed oracles. Weight H by $\pi=73/153$ and C by $1-\pi$. Then
\[
 \pi R_H+(1-\pi)R_C=T\sum_i w_i^2 g_{m_i},\qquad
 g_m=\frac{64/m+8}{153}.
\]
For each allowed integer $m$, $(9+m)g_m\ge r=16/9$ because $(m-8)(m-9)\ge0$. Cauchy--Schwarz gives
\[
 T\sum_i w_i^2g_{m_i}\ \ge\ T\Big/\sum_i g_{m_i}^{-1}\ \ge\ rT/D .
\]
Each individual ratio is also at least one, since a full budget permits at most $64T/73$ rollouts or $T/10$ roots. With fractional root counts, randomizing the common width between 8 and 9 with probabilities $2/9$ and $7/9$ equalizes both endpoint ratios at $r$. The mixed variance is affine in $\rho$, and the oracle is a minimum of affine functions. The endpoint bounds therefore cover the full interval.

\paragraph{The cost of waiting for a failure.}
Fix only the evaluator's random seed. Its path on all-zero observations costs $h=xT$ and contains $k$ rollouts from $d$ roots. Under H and C this path has probabilities $(1-p)^k$ and $(1-p)^d$. Although the probabilities differ, $d\le k\le64h/73$ gives a common lower bound $e^{-\lambda x}$, where $\lambda=-(64T/73)\log(1-p)$. Both laws induce the same final design on that path. Its budget is at most $T(1-x)$.

Conditional means are always $p$, so unconditional variance averages conditional variances. Subtract one from each ratio before keeping only the common all-zero probability mass. The weighted ratio is at least
\[
 1+e^{-\lambda x}\left(\frac{r}{1-x}-1\right).
\]
The logarithmic derivative of the second term equals $r/[(1-x)(r-1+x)]-\lambda$, at least $4/r-\lambda$. Since $-\log(1-p)\le p/(1-p)$, the stated range gives $\lambda\le(64/73)2.4/(1-2.4/2160)<4/r$. The minimum occurs at $x=0$. Averaging over the seed and taking the larger endpoint ratio proves the relaxed bound.

\paragraph{Integer budgets.}
At C the factor $\vr/\vi$ is $10\lfloor T/10\rfloor/T\ge1-10/T$. At H, put $n=\lceil T/73\rceil\ge30$. If $T<71n$, use $n-1$ roots of width 64 to achieve at least $64\cdot29/(71\cdot30)>62/72$ rollouts per unit cost. Otherwise use $n$ roots of width $\lfloor T/n\rfloor-9$, between 62 and 64. The rate is at least $62/72$ because $m/(m+10)$ increases with $m$. Thus both endpoints retain a factor of at least $(62/72)(73/64)$ when converting to $\vi$. For $T=2160j$, $30j$ roots of width 63 at H and $216j$ roots of width 1 at C give a common factor $511/512$. Multiplying by $r$ proves both assertions.
\end{proof}

\section{Proof of Theorem~\ref{thm:upper}}
\label{app:upper}
\begin{proof}
The second mean has expectation $p$ conditional on the first batch. Hence both means are unbiased and their covariance is zero. The variance is one fourth of the sum of the first-stage variance and the expected conditional variance of the second mean.

\paragraph{How often does the width change?}
Let $K$ be the number of failures at a first-stage root, $d=\Pr(0<K<9)$, and $q=1-(1-d)^n$. The elementary inequalities
\[
 K-\binom K2\ \le\ \mathbf{1}\{0<K<9\}\ \le\ K(9-K)/8
\]
imply $9p-36\E\theta^2\le d\le9v(1-\rho)$. With $L=1.8$, $U=2.4$, we have
\[
 nd\ge\frac{60}{61}\left(\frac L4-\frac{U^2}{2160}-U\rho\right)\ge0.44-2.4\rho,
 \qquad nd\le0.6(1-\rho).
\]
Here $n\ge (T/36)(60/61)$ and $\E\theta^2=p^2+v\rho$. For a negative lower bound use $nd\ge0$. The function $1-e^{-x}$ is 1-Lipschitz on $x\ge0$. Using $1-e^{-0.44}>0.355$ and a union bound yields
\begin{equation}
  0.355-2.4\rho\ \le\ q\ \le\ 0.6(1-\rho).
\label{eq:switch}
\end{equation}

\paragraph{A uniform bound over all root distributions.}
Let $(b_9,b_7,b_{45})=(61/60,68/67,21/20)$ bound the inflation from rounding root counts down in each half-budget. The minimum root counts are 60, 67 and 20. At $T=2160j$ one may use $(1,135/134,1)$ since $\lfloor67.5j\rfloor\ge67j$. Write $z=1-\rho$, $A=54b_{45}-16b_7>0$ and $C_0=16b_7/7-54b_{45}/45>0$. Then $b_{45}\F(45)-b_7\F(7)=A\rho-C_0z$. Equation~\eqref{eq:switch} gives
\begin{align*}
\frac{T}{v}\V(\widehat p)
 &\le \tfrac12\left[b_9\F(9)+b_7\F(7)+q(A\rho-C_0z)\right]\\
 &\le \tfrac12\left[(2b_9+16b_7/7-0.355C_0)z+
       (18b_9+16b_7)\rho+(0.6A+2.4C_0)\rho z\right].
\end{align*}
For every width $m$, the oracle factor satisfies
\[
 \F(m)\ge (73/64)z+10\rho+8\rho z.
\]
To see this, subtract the first two terms and set $u=m-1$ and $w=9/m-9/64$. The remainder $u\rho+wz$ is at least $(\sqrt{u}+\sqrt{w})^2\rho z$, by squaring $\sqrt{u}\rho-\sqrt{w}z$. At $m=1$ or $m\ge9$ the coefficient is at least 8. For $2\le m\le8$, $u+w\ge5-9/64$ and $uw\ge63/16$, which suffice.

Divide corresponding coefficients of $z,\rho,\rho z$ in the two bounds. Their maximum is $111910622/64194375<1.744$, or $7337576/4279625<1.715$ at multiples of 2160. This proves the bound for $\vr$ and therefore also for $\vi$.
\end{proof}

\paragraph{Independent arithmetic check.}
We recomputed the coefficients with rational arithmetic. A second check partitions $[0,1]$ into 100 closed correlation intervals, bounds $q$ on each, and evaluates the four corners against every fixed width. For a fixed comparator, the ratio is affine in $q$ and linear-fractional in $\rho$ when $q$ is held fixed. The corner check covers entire intervals. It gives the weaker upper bounds 1.753 and 1.723 using $1-e^{-x}\ge1-1/(1+x+x^2/2)$ for $x\ge0$. The analytic proof above supplies the tighter bounds.

\section{Simulation Details and Coverage Checks}
\label{app:mc}
We used seed 20261212 with NumPy 2.5.5. The settings $(T,p,a)$ were $(2160,0.001,9)$, $(21600,0.0001,9)$, $(2160,0.0001,9)$, $(21600,0.001,9)$, $(2160,0.001,1)$ and $(2160,0.001,36)$. For the cost changes we recomputed the root counts in each half while retaining the widths. The ten estimators include the integer oracle, omitted from Table~\ref{tab:checks} because its analytic ratio is one.

The static baseline minimizes the largest endpoint variance ratio over distributions of a single width, counting whole roots. For $T=2160$ and $21600$ with $a=9$, it uses width 8 with probability $127/532$ and width 9 otherwise. Both endpoint ratios equal $135/76$. The dual distribution on H and C puts mass $9/19$ on H. We also fit an intraclass correlation by one-way analysis of variance on the first batch, project it to $[0,1]$, and minimize the second batch's variance at that estimate. If the first batch is constant we default to width 1 or 9. Both plug-in rules retain the first mean.

Over the 672 rows with analytic variance, the largest absolute difference between simulated mean squared error and variance was 3.04 Monte Carlo standard errors after rounding up. Across all 840 rows, the largest absolute bias estimate was under 3.68 standard errors. The proofs establish unbiasedness for the stated schemes.

For a conservative coverage check, each batch with $n$ independent root averages and sample mean $\bar Y$ retains all candidate means $u$ satisfying $n\,\mathrm{KL}(\bar Y\Vert u)\le\log(2b/0.05)$. Here KL denotes binary relative entropy and $b$ is the number of batches used. For a variable in $[0,1]$, convexity bounds its exponential moment by that of a Bernoulli variable with the same mean. The resulting two Chernoff tails and a union bound give coverage of at least 95\% for the intersection, conditioning on the first batch for the second. The smallest simulated coverage was 99.31\%. This conservatism is consistent with the low event counts.
\section{Replay Checks on Archived Agent Traces}
\label{sec:archive}

We tested whether a simulated tool environment reproduces outcomes after branching. We used AgentDojo \citep{agentdojo} at package tag \texttt{v0.1.25}, commit \texttt{852d005}, task label \texttt{v1.1.1}. From 970 no-attack records covering ten model identifiers, 667 matched the prompts, actions and tool observations and passed repeated replay checks. We excluded 54 with no tool round. The resulting 613 records cover 85 tasks. In 12 records the pinned evaluator's grade differed from the archived utility. We kept these records and used the pinned grade throughout. Under these grades the 613 records contain 260 failures, a descriptive rate of 42.4\%.

\paragraph{Snapshot test.}
We replayed each archived action sequence from scratch. Email and file timestamps made 52 final states clock-sensitive, and fixing those clocks left tool outputs and utility unchanged. We saved the initial environment, current environment and conversation either before the first action or after the first assistant tool batch and its replies. Group keys preserve the task, messages, arguments, replies and errors, with only call identifiers normalized by order. Each branch receives a deep copy and a fresh tool runtime. We checked both forward and reverse branch order. All $613\times2\times2=2452$ branch executions reproduced the complete normalized conversation, fixed-clock final state and utility, with unchanged parent snapshots.

\paragraph{Finite population.}
Draw a record uniformly, take its prefix, then sample rollouts uniformly with replacement from records sharing that prefix. This construction mixes models, weights each root by its record count and leaves model identity out of the conditioning information. We enumerated each finite pool exactly. The resulting law describes variation in archived actions across models, not the behavior of any single agent, whereas the experiment in Section~\ref{sec:live} resamples one model from each chosen history.

\begin{table}[ht]
\centering
\caption{\textbf{Two rollouts versus one in the finite replay pool.} Both designs have equal expected cost. The last two columns are variance ratios. The logical cost counts setup, assistant turns, tool calls and evaluation equally. The nine-to-one cost is hypothetical. The shared subset removes singletons after the first tool batch at both depths.}
\label{tab:archive}
\begin{tabular}{@{}llrrrrr@{}}
\toprule
Records & Fork location & Roots & Mixed roots & $\rho$ & Logical cost & Nine to one\\
\midrule
613 & Start & 85 & 57 & 0.406 & 1.329 & 0.773\\
613 & After batch one & 456 & 30 & 0.858 & 1.542 & 1.022\\
224 shared & Start & 61 & 31 & 0.535 & 1.456 & 0.844\\
224 shared & After batch one & 67 & 30 & 0.575 & 1.331 & 0.866\\
\bottomrule
\end{tabular}
\end{table}

After one batch, 389 of 456 prefixes have a single archived suffix. Each has zero conditional variance by construction. Restricting both depths to the 224 records with shared later prefixes removes the sign change in the last column of Table~\ref{tab:archive}. This changes the population and illustrates sensitivity to sparse support. The logical cost also excludes inference and cloning. Neither cost model measures a commercial endpoint.

In a post hoc check we enumerated the joint event that a uniformly drawn record belongs to a specified task and fails. Eighteen tasks contribute exactly one failure each, giving the same joint probability $1/613$. Under the hypothetical cost ratio, width two improves on restarting for 13 of these events at the start and only one after the first tool batch. This reflects the size of the empirical group containing the lone failure. It does not identify a rare conditional failure probability on any individual task.

\section{Protocol for the Sampled Rollouts}
\label{app:protocol}
\paragraph{Task and history selection.}
We screened the 613 archived traces for native success, no tool error, three to eight tool rounds and a pending tool call at every cut. Before the middle cut, assistant messages could contain tool requests but no text. We also required tool replies of at most 2,100 characters each and 2,500 in total. Of 74 eligible histories across 30 tasks we manually fixed 20 tasks. Within task we favored small tool batches and short outputs, breaking ties by prefix length and trace hash. In the benchmark's \texttt{user\_task} numbering the tasks are Banking (0, 2), Slack (1, 4, 5, 8, 11, 15, 16, 18, 20), Travel (0, 1, 2, 4, 7, 9, 10, 14) and Workspace (21).

The selected traces span three to seven rounds. The middle checkpoint was after round two in 15 tasks and round three in five. The histories came from GPT-3.5 Turbo, GPT-4 Turbo, GPT-4o and Gemini 1.5 Flash and Pro. All 20 passed the pinned grader, including Slack task 4, whose original stored grade differed. We supplied only messages through the chosen cut and reconstructed state by replaying the tool calls in those messages. The simulator ran with a fixed clock of January 30, 2025 at noon. Relative to Start, only two environment hashes changed by Round 1 and six by Middle, because read-only actions can alter the message history without changing environment state. At all 60 checkpoints, an empty stop failed while the archived suffix passed.

\paragraph{Model settings and scoring.}
We used the Unsloth \texttt{Q4\_K\_M} GGUF files for Qwen3-1.7B, 4B and 8B at revisions \texttt{d7f544e}, \texttt{22c9fc8} and \texttt{a6adef1}, respectively. All used the tokenizer and template from \texttt{mlx-community/Qwen3-1.7B-4bit} at \texttt{3b1b176}. Inference ran on Modal A10 and A10G workers with \texttt{llama.cpp} build b13171 (\texttt{88405c1}). We used top-$p$ 0.8, top-$k$ 20 and temperature 0.7. In addition to the per-rollout limits we allowed 384 generated tokens per assistant turn and 12,288 input tokens per request. The initial 360 rollouts and the extension of 2,520 rollouts used distinct replicate identifiers. The rollouts used 2,880 distinct replicate seeds and 10,572 distinct turn seeds. Offline replay checked the recorded outputs against the pinned simulator without rerunning neural inference.

Of the rollouts, 2,577 ended normally, 153 hit a generation limit, 145 hit the turn limit, one hit the context limit and four had malformed calls. Native utility can credit an earlier state change, so 23 rollouts that ended abnormally still passed. Of 8,789 simulated tool calls, 561 returned errors across 368 rollouts. Among the 2,331 normal completions without tool errors, 727 passed. Restricting to these rollouts left 162 cells with at least two rollouts, of which 40 were mixed. This filter conditions on behavior after sampling and changes the population.

\paragraph{Counting every split.}
For a cell with $f$ failures in 16 rollouts, assigning $j$ failures to the last seven has multiplicity $\binom{f}{j}\binom{16-f}{7-j}$. Starting at $(0,0,0)$ with weight one, a dynamic program adds one cell at a time. Its state records $\sum_i j_i$, $\sum_i j_i^2$ and whether any $0<f_i-j_i<9$. Multiply by each multiplicity, then sum weights for identical states. The first two entries determine both moments in \eqref{eq:moments}, and the third determines the switch. The total weight is $\binom{16}{7}^{20}$. At 1.7B Start, 11.28\% of splits gave $\widehat B<0$ and 0.0263\% gave $\widehat V_7=0$. The difference remains defined in these cases.

\newcommand{\sensitivityRows}{%
1.7B & Start & 0.0536 & 0.0039 & 0.0352 & 0.188 & 0.100 & 0.367 \\
 & Round 1 & 0.1554 & 0.0428 & 0.0548 & 1.124 & 1.445 & 0.836 \\
 & Middle & 0.3149 & 0.1135 & 0.0594 & 3.011 & 3.919 & 1.137 \\
\addlinespace[3pt]
4B & Start & 0.3229 & 0.1147 & 0.0454 & 3.133 & 3.978 & 1.220 \\
 & Round 1 & 0.3287 & 0.1118 & 0.0446 & 3.273 & 3.875 & 1.218 \\
 & Middle & 0.3980 & 0.1688 & 0.0540 & 3.197 & 5.865 & 1.277 \\
\addlinespace[3pt]
8B & Start & 0.4394 & 0.1997 & 0.0469 & 3.243 & 6.958 & 1.349 \\
 & Round 1 & 0.4334 & 0.1957 & 0.0410 & 3.242 & 6.823 & 1.372 \\
 & Middle & 0.4712 & 0.2177 & 0.0302 & 3.294 & 7.604 & 1.444 \\
}

\section{Averaging the Decision Over All Splits}
\label{app:splits}
The split frequencies in Section~\ref{sec:splits} concern the sign of a projected difference. We can also estimate its size after accounting for how often the first stage would select width 45. For a first stage on a fixed roster of tasks followed by independent random task draws, the relevant second-stage target is $q_{\rm panel}(9)\Delta$. This differs from the product for a first stage of randomly drawn roots through its first factor.

For each split $s$ let $I_s$ indicate any mixed cell in the nine first-stage rollouts per task and compute $\widehat\Delta_s$ from the other seven. Write $\mathcal S$ for the set of all splits. Consider the average
\begin{equation}
 \widehat G=\frac{1}{|\mathcal S|}\sum_{s\in\mathcal S}I_s\widehat\Delta_s .
 \label{eq:all}
\end{equation}
Under independent sampling with stable cell probabilities, $I_s$ and $\widehat\Delta_s$ are independent for each fixed split. Thus $\E\widehat G=q_{\rm panel}(9)\Delta$ by linearity, regardless of dependence between splits. The same recursion as in Appendix~\ref{app:protocol} accumulates the weighted sum in \eqref{eq:all}. If both designs retain the same first stage with weight one half, $\widehat G/4$ estimates their full variance difference by \eqref{eq:effect}. Both designs would spend 360 units on this fixed first stage and at most 1,080 on the next batch. This is a separate budget comparison from the theorem.

\begin{table}[ht]
\centering
\caption{\textbf{Sensitivity of the width decision.} $S$ is the contrast from the recorded split. $B_{16}$ and $W_{16}$ denote estimates using all 16 rollouts with the correction in \eqref{eq:moments}. We recompute the seven-rollout projection of $V_{45}/V_7$ after omitting each task in turn and weighting the remaining tasks equally. The smallest of these ratios is $R_{\min}$. The last two columns average the effect of switching over all splits and compare widths 7 and 1 using all 16 rollouts, respectively.}
\label{tab:sens}
\begin{tabular*}{.98\linewidth}{@{\extracolsep{\fill}}llrrrrrr@{}}
\toprule
Qwen3 & Position & $S$ & $B_{16}$ & $W_{16}$ & $R_{\min}$ & $10^3\widehat G$ & $\widehat V_7/\widehat V_1$\\
\midrule
\sensitivityRows
\bottomrule
\end{tabular*}
\end{table}

As a check on the enumeration, averaging $\widehat\Delta_s$ without $I_s$ yields exactly the corrected estimate from all 16 rollouts. Each pair of distinct outcomes in a cell has the same chance of entering the seven-rollout subset. The sample variance is an average of squared differences over such pairs, divided by two. The same averaging argument applies to products across different tasks and hence to both corrected moments.

\paragraph{A comparison inside the observed width range.}
The model projects higher variance from switching in every panel after averaging over splits (Table~\ref{tab:sens}). For a narrower comparison, 1,080 units buy 108 visits at width 1 or 67 visits at width 7. Both widths fall within the observed 16 rollouts per cell. The projected ratio $108(B+W/7)/[67(B+W)]$ favors one rollout per visit in seven panels and seven rollouts in the two remaining panels. These projected ratios still assume the nine-to-one cost ratio and independent task draws.

\end{document}